\documentclass[journal]{IEEEtran}
\usepackage[T1]{fontenc}
\usepackage{amsmath,amssymb,amsfonts}
\usepackage{graphicx,booktabs,array,multirow}
\usepackage{cite,url}
\usepackage{stfloats}
\usepackage[hidelinks]{hyperref}
\newcommand{\KO}{\mathrm{KO}}
\newcommand{\CSD}{\mathrm{CSD}}
\newcommand{\SCH}{\mathrm{SCH}}

\newcommand{\softmax}{\operatorname{softmax}}
\newcommand{\clip}{\operatorname{clip}}
\newcommand{\round}{\operatorname{round}}
\newcommand{\R}{\mathbb{R}}
\begin{document}
\title{Chiaro: Decoupled Style Flow via Pre-RoPE Attention and Depth Routing for Fast Unified Stylization}
\author{Xin~Ma,
        Gengyun~Jia,
        Tien-Tsin~Wong,~\IEEEmembership{Member,~IEEE},
        Cunjian~Chen,~\IEEEmembership{Senior~Member,~IEEE},
        and~Bing-Kun~Bao,~\IEEEmembership{Senior~Member,~IEEE}%
\thanks{Xin Ma, Tien-Tsin Wong, and Cunjian Chen are with Monash University, Melbourne, VIC 3800, Australia (e-mail: \{xin.ma1, tt.wong, cunjian.chen\}@monash.edu).}%
\thanks{Gengyun Jia and Bing-Kun Bao are with Hefei University of Technology, Hefei 230601, China (e-mail: \{gengyunjia, bingkunbao\}@hfut.edu.cn). \emph{(Corresponding author: Gengyun Jia.)}}}
\maketitle
\begin{abstract}
Reference-guided stylization transfers brushwork and colors from a reference artwork while preserving scene structure. In frozen step-distilled multimodal diffusion transformers, direct reference attention copies layouts because rotary position embeddings (RoPE) align spatially matched tokens. Blocking this attention prevents layout copying but weakens brushwork, whereas boosting the indirect prompt path reintroduces reference objects. Depth analysis in four-step denoising shows that early style injection corrupts layout and geometry, while deep single-stream blocks primarily refine brushwork. We propose Chiaro, a training-free decoupled style flow framework unifying stylized text-to-image (T2I) generation and image-to-image (I2I) style transfer in four denoising steps without inversion or backpropagation. Chiaro blocks direct reference attention to prevent layout copying and separates global and local style transfer: regularized whitening and coloring on the predicted clean latent aligns global statistics, while a deep single-stream branch computes style attention before RoPE (pre-RoPE) to recover brushwork. For artworks with large blank backgrounds, such as ink wash and watercolor paintings, gated background suppression is introduced to downweight blank background regions while leaving dense paintings unchanged. For I2I, asymmetric depth routing assigns content and style references to separate depth ranges, retaining content attention in shallow blocks to preserve scene structure and activating pre-RoPE style attention in deep blocks. Generating $1024\times1024$ images in four forward steps without inversion or backpropagation, Chiaro achieves the highest aggregate style-content balance across our T2I and I2I benchmark comparisons against training-free and learning-based baselines. It also supports strength control, dual-reference fusion, and cross-backbone transfer without retraining. Our project page is available at \url{https://jiagengyun-cs.github.io/chiaro_project}.
\end{abstract}

\section{Introduction}\label{sec:intro}
\IEEEPARstart{T}{ext} prompts alone rarely capture the brushwork, texture, and color palette of a specific painting. A reference artwork provides these visual details directly. Reference-guided artistic stylization uses a reference image to support two common tasks: stylized text-to-image (T2I) generation and image-to-image (I2I) style transfer. Because interactive creation requires low latency, practical workflows increasingly rely on step-distilled diffusion models~\cite{dopsd}. Among recent architectures, multimodal diffusion transformers (MMDiTs)~\cite{sd3,flux} such as the step-distilled FLUX.2-klein~\cite{flux2klein} process text prompts and reference images together in four denoising steps, making them an attractive frozen backbone for fast unified stylization.

\begin{figure*}[!t]
\centering\includegraphics[width=0.95\textwidth]{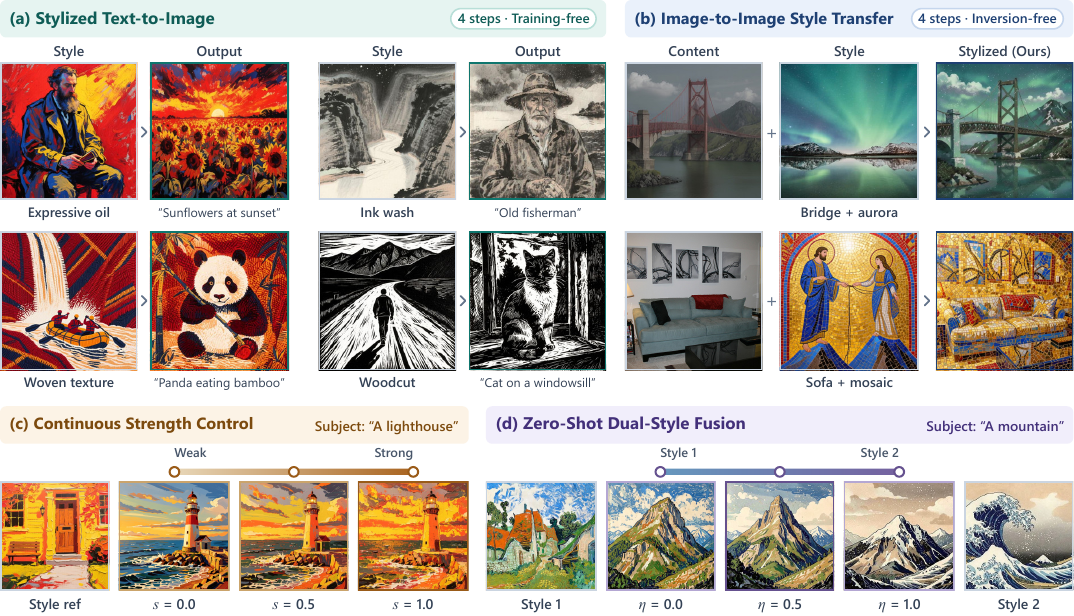}
\caption{Chiaro unifies (a) stylized T2I generation, (b) inversion-free I2I style transfer, (c) continuous strength control ($s \in [0,1]$), and (d) dual-reference fusion ($\eta \in [0,1]$) at $1024^2$ in four forward steps. 
}
\label{fig:teaser}
\end{figure*}

However, existing stylization methods struggle to achieve high brushwork quality, fast inference, and support for both T2I and I2I tasks at the same time. Learning-based methods require curated datasets, adapter training, or per-style fine-tuning~\cite{styledrop,ipadapter,styleshot,csgo,uso,splitflux}. Training-free methods avoid extra training, yet they still face a trade-off between speed and visual quality. Fast attention injection often copies the reference layout or transfers only coarse colors~\cite{alignedgen,untwistingrope}. Conversely, methods based on inversion or test-time optimization incur high runtime and GPU memory costs~\cite{styleid,rbmodulation,dualrf,sure,hyperion,motifflow}.

To understand why fast training-free stylization fails in few-step inference, we analyze the attention paths in the step-distilled FLUX.2-klein. In native multimodal self-attention, rotary position embeddings (RoPE) align target queries with spatially matched reference keys, which causes strong layout copying~\cite{untwistingrope}. Blocking direct target-to-reference attention (attention knockout)~\cite{vlbinding} prevents layout copying. Style cues then pass only through an indirect prompt path, which weakens fine brushwork. Moreover, increasing guidance along that prompt path does not restore brushwork; instead, it reintroduces objects from the reference image into the generated scene (semantic leakage). Recovering coherent brushwork without copying layouts therefore requires direct visual attention to the style image without the spatial bias of RoPE.

Based on these observations, we propose Chiaro, a training-free decoupled style flow framework for four-step high-resolution stylization without inversion or backpropagation (Fig.~\ref{fig:teaser}). Our main idea is to separate global style alignment from local brushwork transfer. At each denoising step, we keep direct target-to-style attention blocked to prevent layout copying, and align global channel statistics using a regularized whitening and coloring transform (WCT) on the predicted clean latent. Operating on the predicted clean latent avoids the noise mismatch between noisy states and the clean style latent. To transfer local brushwork while preserving spatial coherence~\cite{untwistingrope,motifflow}, we keep RoPE in native self-attention and add an auxiliary pre-RoPE style branch. This branch computes attention weights from target queries and style keys extracted before applying RoPE and uses them to aggregate style values. For artworks with large blank backgrounds, such as ink wash and watercolor paintings, gated background suppression is introduced to lower the weight of blank background regions while leaving dense paintings unchanged.

The depth at which style features are injected is also critical~\cite{alignedgen,splitflux}. Probing the auxiliary branch across blocks in four-step FLUX.2-klein reveals distinct roles by depth. Style injection into double-stream blocks corrupts global composition, while injection into shallow single-stream blocks deforms object geometry. In contrast, deep single-stream blocks mainly refine local brushwork. We therefore restrict the auxiliary pre-RoPE style branch to deep single-stream blocks. To support inversion-free I2I style transfer, we introduce asymmetric depth routing, which assigns the content and style reference streams to separate depth ranges. Native target-to-content attention stays open in double-stream and shallow single-stream blocks to preserve scene layout and object structure. In deep blocks, content attention closes and the pre-RoPE style branch activates so photographic details do not override brushwork. Within the same four-step denoising process, the framework also supports continuous strength control and dual-reference fusion.

We evaluate Chiaro at $1024\times1024$ resolution on public T2I and I2I benchmarks using a single A100 GPU. On the T2I benchmarks, Chiaro achieves the highest aggregate style-content balance in both training-free and adapter comparisons while requiring only four forward steps without inversion or backpropagation. On the I2I benchmark, it achieves the highest mean style-content balance and lowest $\mathrm{FID}_{64}$ and $\mathrm{ArtFID}_{64}$ with zero under-transfer failures while preserving scene structure. Without retraining or a new layer search, the normalized I2I depth split also transfers to 50-step undistilled FLUX.2-klein-base and 16-step FLUX.3-klein (cross-backbone transfer).

Our main contributions are summarized as follows:
\begin{itemize}
    \item We diagnose how attention paths and block depth affect layout copying, semantic leakage, and brushwork in a frozen step-distilled four-step MMDiT.
    \item We propose Chiaro, a training-free, inversion-free, and gradient-free framework combining clean-latent WCT for global statistics, a deep pre-RoPE style branch for brushwork, and gated background suppression for artworks with large blank backgrounds.
    \item We unify four-step T2I generation and inversion-free I2I style transfer via asymmetric depth routing, keeping scene structure in shallow blocks and brushwork in deep blocks to achieve strong style-content balance at low inference cost.
\end{itemize}

\begin{figure*}[!t]
\centering\includegraphics[width=0.90\textwidth]{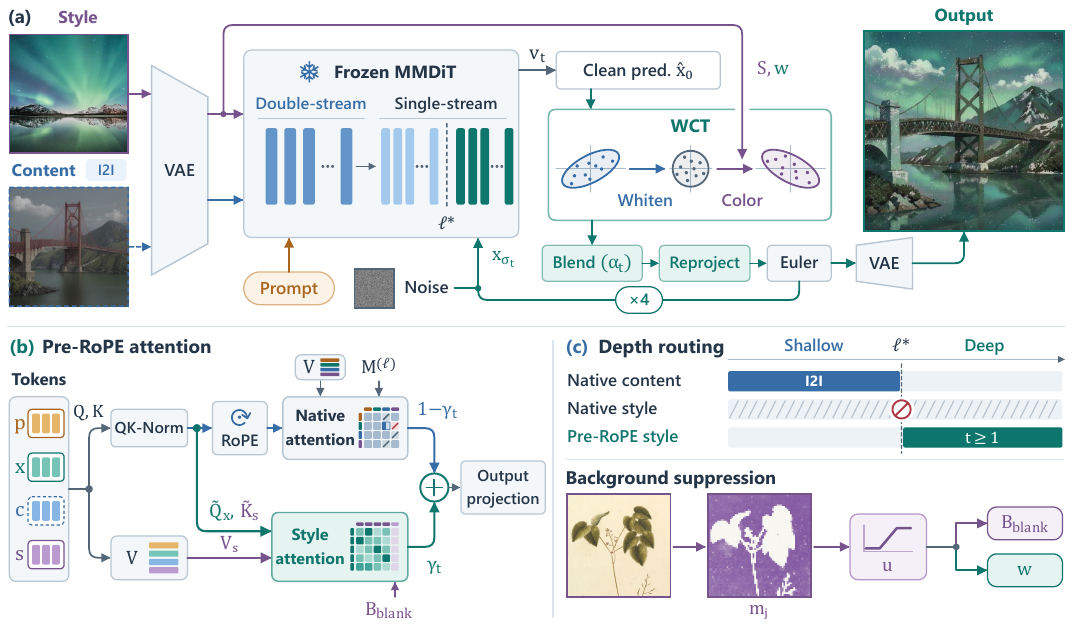}
\caption{Overview of Chiaro. (a) Four-step denoising with clean-latent WCT alignment and velocity reprojection. (b) Auxiliary pre-RoPE style attention in deep single-stream blocks ($\ell\ge\ell^*$, $t\ge1$). (c) Asymmetric attention routing for T2I/I2I and gated background suppression.}\label{fig:arch}
\end{figure*}

\section{Related Work}\label{sec:related}
\textbf{Learning-based stylization} decouples style from content via per-exemplar adapters (StyleDrop~\cite{styledrop}, visually gated LoRA in SplitFlux~\cite{splitflux}), reusable cross-attention interfaces (IP-Adapter~\cite{ipadapter}, InstantStyle~\cite{instantstyle}), or disentangled encoders trained on curated datasets (DEADiff~\cite{deadiff}, StyleShot~\cite{styleshot}, CSGO~\cite{csgo}, USO~\cite{uso}). These methods require dataset curation, adapter training, or per-style tuning, and naive fine-tuning degrades step-distilled models without on-policy self-distillation~\cite{dopsd}. Chiaro keeps every backbone weight frozen.

\textbf{Training-free diffusion and flow stylization} guides frozen backbones via inversion, trajectory fusion, attention control, or test-time optimization. On UNets and early flow models, StyleID~\cite{styleid}, RB-Modulation~\cite{rbmodulation}, and Dual Rectified Flows~\cite{dualrf} rely on inversion, stochastic control, or 50-step parallel trajectories; OmniPainter~\cite{omnipainter} runs in six steps via latent consistency~\cite{lcm} and noisy-feature AdaIN, but is restricted to UNet T2I. On diffusion transformers, AlignedGen~\cite{alignedgen} and Untwisting RoPE~\cite{untwistingrope} reduce layout copying via shifted indices or frequency-rebalanced RoPE, but under-transfer dense brushwork in few-step generation. StyleID++~\cite{styleidpp} is closest to our attention design in keeping native RoPE while removing rotation from cross-image retrieval logits, but it relies on multi-step sampling and content self-attention affinity refinement rather than unified four-step generation. Iterative optimizers (SuRe~\cite{sure}, Hyperion~\cite{hyperion}, MotifFlow~\cite{motifflow}) use multi-step optimization, inversion, or backpropagation, incurring high runtime and GPU memory overhead. In contrast, Chiaro achieves fast, inversion-free, and gradient-free stylization for both T2I and I2I within four forward steps on a frozen step-distilled backbone.

\textbf{MMDiT interpretability and RoPE control.} Prior studies report structured layer roles in MMDiTs: Stable Flow~\cite{stableflow} localizes editing layers, FreeFlux~\cite{freeflux} shows non-monotonic depth sensitivity to RoPE perturbations, and SplitFlux~\cite{splitflux} and AlignedGen~\cite{alignedgen} observe content-style separation across block types. On FLUX.2-klein, Ge \emph{et al.}~\cite{vlbinding} use attention knockout to separate direct copying from indirect text transfer, while Mikaeili \emph{et al.}~\cite{untwistingrope} link spatial copying to high-frequency RoPE bands. We extend these insights by diagnosing semantic leakage along the prompt path and routing content and pre-RoPE style attention across block depth in four-step inference.

\section{Methodology}\label{sec:method}
Fig.~\ref{fig:arch} summarizes our framework across clean-latent WCT alignment, auxiliary pre-RoPE style attention, and asymmetric depth routing.

\subsection{Preliminaries: Rectified-Flow MMDiTs and RoPE}\label{sec:method_prelim}
We adopt rectified flow~\cite{flowmatching,rectifiedflow}, which connects clean data ($\sigma=0$) to Gaussian noise $\epsilon\sim\mathcal N(0,I)$ ($\sigma=1$) and integrates a velocity ODE over $T=4$ denoising steps indexed by $t\in\{0,\dots,T-1\}$ from $\sigma_0=1$ to $\sigma_T=0$:
\begin{equation}
 x_\sigma=(1-\sigma)x_0+\sigma\epsilon,\quad
 dx_\sigma/d\sigma=v_\theta(x_\sigma,\sigma,p,\mathcal R),
 \label{eq:flow}
\end{equation}
conditioned on the prompt $p$ and reference latents $\mathcal R$. Our frozen backbone is the step-distilled FLUX.2-klein-9B~\cite{flux2klein}, comprising 8 double-stream blocks and 24 single-stream blocks. A spatially packed VAE encoder $\mathcal E(\cdot)$ maps each image $I$ to $C=128$ latent channels. Starting from pure noise without inversion, T2I sets $\mathcal R=\{\mathcal E(I_s)\}$ with the style image $I_s$, and I2I sets $\mathcal R=\{\mathcal E(I_c),\mathcal E(I_s)\}$ with the content image $I_c$ and style image $I_s$. We denote the unmodified backbone under the T2I and I2I settings as Native I2I and Native Dual, respectively.

Double-stream blocks apply separate projections to prompt and visual tokens before joint self-attention, whereas single-stream blocks process all tokens with shared projections. In each attention head of width $d_h$, QK-Norm produces normalized queries $\tilde q_m$ and keys $\tilde k_n$, whereas values $v_n$ bypass QK-Norm. Multi-axis RoPE~\cite{rope,untwistingrope} applies planar rotations $R_\Theta(\cdot)$ from token coordinates $\mathrm{pos}_m,\mathrm{pos}_n$, yielding the attention logit $L_{mn}$ and the head output $O_m=\sum_n\softmax_n(L_{mn})v_n$:
\begin{equation}
 L_{mn}=\frac{\tilde q_m^\top R_\Theta(\mathrm{pos}_n-\mathrm{pos}_m)\tilde k_n}{\sqrt{d_h}}+M_{mn},
 \label{eq:attention}
\end{equation}
where the block mask $M$ sets blocked attention entries to $-\infty$ and permitted entries to zero.

\subsection{Motivation: Bottleneck, Semantic Leakage, and Depth Split}\label{sec:method_motiv}
\begin{figure}[!t]
\centering\includegraphics[width=0.98\columnwidth]{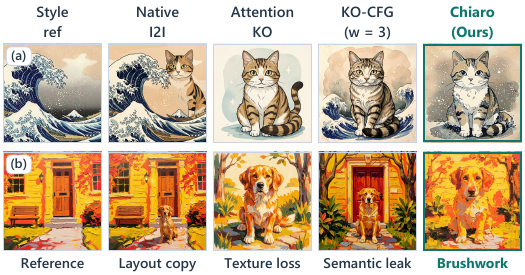}
\caption{Qualitative diagnosis on (a) Ukiyo-e (``Draw Cat in this style'') and (b) Impasto (``Draw Dog in this style'') with a shared prompt and initial noise within each row.}
\label{fig:diagnosis}
\end{figure}

\textbf{Texture bottleneck and semantic leakage.} In Eq.~\eqref{eq:attention}, $R_\Theta(\mathrm{pos}_n-\mathrm{pos}_m)$ biases attention toward spatially aligned target queries and reference keys, copying reference layouts onto the canvas, as shown by Native I2I in Fig.~\ref{fig:diagnosis}. Attention knockout (KO)~\cite{vlbinding} blocks direct target-to-reference attention and suppresses layout copying, leaving an indirect path where prompt tokens attend to the reference in early blocks and condition target tokens later. Because prompt tokens encode coarse semantics, this path conveys broad medium and palette cues but loses fine reference texture and brushwork. To test whether stronger prompt guidance recovers brushwork, we evaluate a classifier-free guidance probe (KO-CFG), $v_{\mathrm{cfg}}=v_{\mathrm{null}}+w(v_{\KO}-v_{\mathrm{null}})$, where $v_{\mathrm{null}}$ blocks all reference attention. At $w=3$, KO-CFG fails to restore fine brushwork and instead reintroduces reference objects, such as breaking waves in (a) and a red wooden door in (b). Recovering fine brushwork without copying layouts or leaking reference objects therefore requires direct visual attention to the style image with RoPE bypassed, as shown by Chiaro in the rightmost column.

\textbf{Depth hierarchy across blocks.} Because removing RoPE inside native self-attention harms spatial coherence~\cite{untwistingrope,motifflow}, we keep native RoPE and add an auxiliary pre-RoPE style branch. Probing this branch across depth reveals distinct layer roles: double-stream blocks strongly affect global layout, shallow single-stream blocks control object geometry, and deep single-stream blocks refine surface brushwork. We therefore split the $L_s$ single-stream blocks at the boundary $\ell^*=\round(\tau_s L_s)$ via normalized depth $\tau_s\in[0,1]$, keeping auxiliary style injection off in double-stream and shallow single-stream blocks ($\ell<\ell^*$) and enabling it only in deep single-stream blocks ($\ell\ge\ell^*$; Sec.~\ref{sec:exp_ablation}).

\subsection{Attention Knockout and Blank-Aware Clean-Latent WCT}\label{sec:method_wct}
As shown in Fig.~\ref{fig:arch}(a), we denote target image tokens by $x$ and block direct target-to-style attention by setting $M_{x,s}=-\infty$ in every native block~\cite{vlbinding}, while preserving prompt-to-style, within-style, and target-prompt interactions.

At step $t$, we compute the predicted clean latent $\hat x_0=x_{\sigma_t}-\sigma_t v_t$ from Eq.~\eqref{eq:flow}. To align global channel statistics without noise mismatch, we apply regularized WCT between $\hat x_0$ and the clean style latent $S=\mathcal E(I_s)\in\R^{N_s\times C}$ ($N_s$ tokens). Let $(\mu_x,\Sigma_x)$ denote the channel mean and covariance of $\hat x_0$, and let $(\mu_s,\Sigma_s)$ denote the weighted channel mean and covariance of $S$ under normalized per-token weights $w_j$ satisfying $\sum_{j=1}^{N_s} w_j=1$, with uniform weights $w_j=1/N_s$ for dense paintings and blank-suppressed weights defined in Eq.~\eqref{eq:blank_gate} (Sec.~\ref{sec:method_style}) for artworks with large blank backgrounds. The exact covariance denominator and $\sigma$ schedule are detailed in Supplementary Material, Sec.~S-I. To stabilize matrix square-root inversion in FP32, we regularize each covariance matrix as $\widetilde\Sigma=\Sigma+\varepsilon I$ with $\varepsilon=\max(10^{-2},\,0.02\,\mathrm{tr}(\Sigma)/C)$. Given the blending weight $\alpha_t\in[0,1]$, we apply regularized WCT~\cite{wct}, blend the result with $\hat x_0$, and reproject the velocity as follows:
\begin{align}
 \hat x_0^{\mathrm{wct}}&=(\hat x_0-\mathbf1\mu_x)\widetilde\Sigma_x^{-1/2}\widetilde\Sigma_s^{1/2}+\mathbf1\mu_s,
 \label{eq:wct}\\
 \hat x_0^{\mathrm{sty}}&=(1-\alpha_t)\hat x_0+\alpha_t\hat x_0^{\mathrm{wct}},\nonumber\\
 v_t^{\mathrm{new}}&=(x_{\sigma_t}-\hat x_0^{\mathrm{sty}})/\sigma_t,
 \label{eq:projection}
\end{align}
followed by the Euler update $x_{\sigma_{t+1}}=x_{\sigma_t}+(\sigma_{t+1}-\sigma_t)v_t^{\mathrm{new}}$ for $\sigma_t>0$. Both T2I and I2I share $\alpha=[0.65,0.48,0.38,0.22]$. Because the channel mean $\mu_s$ and covariance $\Sigma_s$ pool across spatial positions without encoding token coordinates, Eq.~\eqref{eq:wct} aligns global color and tone statistics without transferring the spatial layout.

\subsection{Auxiliary Pre-RoPE Style Attention and Gated Background Suppression}\label{sec:method_style}
At denoising steps $t\ge1$ and deep single-stream blocks $\ell\ge\ell^*$, we extract post-QK-Norm, pre-RoPE target queries $\widetilde Q_x$ and style keys $\widetilde K_s$ along with style values $V_s$, as illustrated in Fig.~\ref{fig:arch}(b). The auxiliary branch computes a RoPE-free attention output $A_s$ and blends it with the native knockout output $O_x^{\KO}$ via the weight $\gamma_t\in[0,1]$ before the output projection:
\begin{align}
 A_s&=\softmax\!\left(\frac{\widetilde Q_x\widetilde K_s^\top}{\sqrt{d_h}}
                  +\mathbf1 B_{\mathrm{blank}}^\top\right)V_s,
 \label{eq:style_attention}\\
 O_x^{\mathrm{new}}&=(1-\gamma_t)O_x^{\KO}+\gamma_t A_s.
 \label{eq:fusion}
\end{align}
Here, $B_{\mathrm{blank}}\in\R^{N_s}$ is a per-token attention bias that equals $\mathbf 0$ for dense paintings and suppresses blank background tokens when large unpainted regions are present. Without RoPE, the auxiliary branch matches target queries to style keys primarily by feature similarity rather than spatial position. We disable this branch at denoising step $t=0$ by setting $\gamma_0=0$ to avoid early layout leakage~\cite{sure}, and both T2I and I2I share $\gamma=[0,0.45,0.45,0.25]$.

On artworks with large blank backgrounds, such as ink wash and watercolor paintings, background tokens dominate style attention and shift WCT statistics, washing out transferred strokes. Local gradient magnitude alone cannot separate blank background regions from smooth painted areas such as the sky or skin. Therefore, for each $16\times16$ RGB patch $j$ of $I_s$ corresponding to style token $j$, we evaluate three visual cues: low local gradient, small color distance to the image border median, and high luminance. Combining three smooth sigmoid indicators over these cues yields a soft blankness score $m_j\in[0,1]$, whose exact patch formulas and thresholds are provided in Supplementary Material, Sec.~S-I. We first average $m_j$ to measure the overall blank fraction $\rho_{\mathrm{blank}}=\frac{1}{N_s}\sum_{j=1}^{N_s} m_j$. Based on $\rho_{\mathrm{blank}}$, an activation gate $u\in[0,1]$ controls how strongly blank tokens are downweighted in style attention (Eq.~\eqref{eq:style_attention}) via $B_{\mathrm{blank},j}$ and in WCT statistics $(\mu_s,\Sigma_s)$ via $w_j$:
\begin{align}
 u&=\clip\!\left(\frac{\rho_{\mathrm{blank}}-0.25}{0.35},\,0,\,1\right),\nonumber\\
 B_{\mathrm{blank},j}&=-\beta_a u m_j,\qquad
 w_j=\softmax_j(-\beta_w u m_j),
 \label{eq:blank_gate}
\end{align}
where $(\beta_a,\beta_w)=(1.4,1.0)$. The gate remains off ($u=0$) when $\rho_{\mathrm{blank}}\le0.25$ and increases linearly to $u=1$ at $\rho_{\mathrm{blank}}\ge0.60$. Thus, dense paintings ($\rho_{\mathrm{blank}}\le0.25$) yield $B_{\mathrm{blank}}=\mathbf 0$ and uniform weights $w_j=1/N_s$, leaving them strictly unchanged.

\subsection{Asymmetric Depth Routing and Training-Free Extensions}\label{sec:method_ext}
Chiaro extends to inversion-free I2I via asymmetric depth routing, as illustrated in Fig.~\ref{fig:arch}(c). Here, asymmetry refers to assigning the content and style reference streams to separate depth ranges: native target-to-content attention stays open only in shallow blocks to preserve scene layout, whereas the auxiliary pre-RoPE style branch activates only in deep blocks to inject brushwork. Over token groups $(p,x,c,s)$ denoting prompt, target, content, and style tokens, the native joint self-attention mask is
\begin{equation}
 M^{(\ell)}=\begin{bmatrix}
 0&0&-\infty&0\\
 0&0&a_\ell&-\infty\\
 0&0&0&-\infty\\
 0&0&-\infty&0
 \end{bmatrix},
 \label{eq:routing}
\end{equation}
where $a_\ell=0$ in double-stream and shallow single-stream blocks ($\ell<\ell^*$), and $a_\ell=-\infty$ in deep single-stream blocks ($\ell\ge\ell^*$). This mask blocks direct attention between content and style tokens within joint self-attention and prevents prompt tokens from attending to content tokens. Target-to-content attention remains open with native RoPE in shallow blocks to preserve scene structure, then closes in deep blocks so photographic details do not override brushwork while pre-RoPE style attention in Eq.~\eqref{eq:style_attention} activates at denoising steps $t\ge1$. For T2I, group $c$ is omitted. On FLUX.2-klein with $L_s=24$, we set $\ell^*=8$ ($\tau_s=1/3$) for T2I and $\ell^*=10$ ($\tau_s\simeq0.42$) for I2I. The full four-step pseudocode is provided in Supplementary Material, Algorithm~1.

\textbf{Training-free extensions.} The same framework supports three zero-shot capabilities without retraining (complete formulations and schedules in Supplementary Material, Sec.~S-I). First, for \emph{strength control}, multiplying the style weights ($\alpha_t$, $\gamma_t$, and the suppression weights in Eq.~\eqref{eq:blank_gate}) by $s\in[0,1]$ interpolates from the attention knockout baseline ($s=0$, where direct style attention and WCT are disabled while the indirect prompt path remains active) to full stylization ($s=1$). Second, for \emph{dual-reference fusion}, two style references are combined with the mixing weight $\eta\in[0,1]$ by interpolating their WCT statistics and concatenating their pre-RoPE keys and values with log-weight attention biases~\cite{motifflow}. Third, for \emph{cross-backbone transfer}, parameterizing the split by normalized depth $\tau_s=\ell^*/L_s$ transfers directly across different sampling steps and network depths without layer search.

\section{Experiments}\label{sec:experiments}
\subsection{Benchmarks and Metrics}\label{sec:exp_setup}
Following Hyperion~\cite{hyperion}, we evaluate T2I on the 234-pair benchmark (39 styles $\times$ 6 prompts) and on the 105-pair split (21 style families $\times$ 5 prompts) for comparison against trained style adapters. For I2I, we evaluate all methods on the 40-pair benchmark (5 contents $\times$ 8 styles). For quantitative evaluation, we also follow~\cite{hyperion} and report CSD~\cite{csd} for style fidelity, STM~\cite{hyperion} for brushwork alignment, VGG19 Gram distance~\cite{vgg} for multi-scale texture, CLIP-T~\cite{clip} (T2I) and CLIP-I and LPIPS~\cite{lpips} (I2I) for target fidelity, the Pearson correlation of DINOv2~\cite{dinov2} patch self-similarity for layout leakage (lower is better), $\mathrm{FID}_{64}$ and $\mathrm{ArtFID}_{64}$~\cite{artfid} for style distribution distance and overall I2I quality, and $\SCH$ for style-content balance (extended analogously to T2I with CLIP-T). We additionally report global DINOv2 cosine similarity to the content image for I2I structural preservation and the under-transfer failure rate (Fail\%, percentage of pairs with $\CSD<0.30$). Benchmark specifications, implementation details, per-seed aggregation formulas, prompt templates, and random seeds are provided in Supplementary Material, Sec.~S-I.
\subsection{Stylized Text-to-Image Evaluation}\label{sec:exp_t2i}
\begin{table*}[!t]
\centering
\caption{Stylized T2I comparison. Grad.: test-time backpropagation (Y/N). \textbf{Bold} and \underline{underline} mark the best and second-best gradient-free methods; efficiency is detailed in Tab.~\ref{tab:matrix}.}
\label{tab:t2i}
\footnotesize
\setlength{\tabcolsep}{0pt}
\renewcommand{\arraystretch}{1.05}
\begin{tabular*}{\textwidth}{@{\extracolsep{\fill}}lccrrrrrrr@{}}
\toprule
& & & \multicolumn{4}{c}{Core Metrics} & \multicolumn{3}{c}{Texture \& Copying} \\
\cmidrule(lr){4-7} \cmidrule(lr){8-10}
Method & Steps & Grad. & CSD$\uparrow$ & CLIP-T$\uparrow$ & SCH$\uparrow$ & Fail\%$\downarrow$ & STM$\uparrow$ & Layout$\downarrow$ & Gram$\downarrow$ \\
\midrule
\multicolumn{10}{@{}l}{\textit{Gradient-based test-time optimization}} \\
Hyperion ($512^2$)~\cite{hyperion} & 25 & Y & 0.6376 & 0.2733 & 0.4174 & 0.00 & 0.6938 & 0.3469 & 2.8147 \\
Hyperion ($1024^2$)~\cite{hyperion} & 25 & Y & 0.5236 & 0.2866 & 0.3874 & 1.28 & 0.6905 & 0.3535 & 4.1565 \\
\cmidrule(lr){1-10}
\multicolumn{10}{@{}l}{\textit{Training-free, gradient-free methods}} \\
Untwisting RoPE~\cite{untwistingrope} & 4 & N & 0.2357 & \textbf{0.3069} & 0.2690 & 70.51 & 0.4887 & \underline{0.3487} & 4.6341 \\
Attention Knockout~\cite{vlbinding} & 4 & N & 0.3681 & \underline{0.3054} & 0.3353 & 32.91 & 0.3915 & 0.3521 & 5.6760 \\
OmniPainter~\cite{omnipainter} & 6 & N & 0.4525 & 0.2874 & 0.3606 & 17.52 & 0.4978 & \textbf{0.3335} & 4.3399 \\
AlignedGen~\cite{alignedgen} & 30 & N & 0.4604 & 0.2745 & 0.3555 & \underline{13.68} & \underline{0.6307} & 0.3576 & \underline{4.0177} \\
Native I2I~\cite{flux2klein} & 4 & N & \underline{0.4638} & 0.2973 & \underline{0.3713} & 19.66 & 0.4733 & 0.4139 & 5.2657 \\
\textbf{Chiaro (Ours)} & 4 & N & \textbf{0.6095} & 0.2930 & \textbf{0.4226} & \textbf{0.85} & \textbf{0.6756} & 0.3502 & \textbf{3.3080} \\
\bottomrule
\end{tabular*}
\end{table*}

We evaluate all training-free baselines locally under the shared protocol (Supplementary Material, Sec.~S-I). Among gradient-free methods, Chiaro ranks first on five of seven metrics and improves brushwork alignment over attention knockout at comparable layout leakage. Our four-step Chiaro at $1024^2$ achieves the highest style-content balance in Tab.~\ref{tab:t2i} (0.4226 SCH vs.\ 0.4174 for 25-step Hyperion at $512^2$ and 0.3874 at $1024^2$), with two under-transfer failures in 234 pairs. SCH varies little across five random seeds ($0.4190\pm0.0026$, Supplementary Material, Tab.~XI). The mean is comparable to the score of 25-step gradient-based Hyperion at $512^2$ and well above those of all gradient-free baselines.

\begin{table}[!tb]
\centering
\caption{T2I comparison against learning-based style adapters (Adp.: trained adapter, TF: training-free). \textbf{Bold} and \underline{underline} mark the best and second-best results.}\label{tab:t2i_adapter}
\footnotesize
\setlength{\tabcolsep}{0pt}
\renewcommand{\arraystretch}{1.08}
\begin{tabular*}{\columnwidth}{@{\extracolsep{\fill}}lcrrrr@{}}
\toprule
Method & Type / Steps & CSD$\uparrow$ & CLIP-T$\uparrow$ & SCH$\uparrow$ & Fail\%$\downarrow$ \\
\midrule
IP-Adapter (FLUX)~\cite{ipadapter} & Adp. & 0.4196 & 0.2895 & 0.3485 & 26.67 \\
USO (FLUX)~\cite{uso} & Adp. & 0.4540 & \textbf{0.3114} & 0.3760 & 13.33 \\
StyleShot~\cite{styleshot} & Adp. & 0.4894 & 0.2749 & 0.3668 & 12.38 \\
CSGO (SDXL)~\cite{csgo} & Adp. & 0.5063 & 0.2806 & 0.3769 & 8.57 \\
MegaStyle-FLUX~\cite{megastyle} & Adp. / 30 & \underline{0.6096} & 0.2946 & \underline{0.4238} & \textbf{0.00} \\
\cmidrule(lr){1-6}
\textbf{Chiaro (Ours)} & TF / 4 & \textbf{0.6202} & \underline{0.3005} & \textbf{0.4317} & \textbf{0.00} \\
\bottomrule
\end{tabular*}
\end{table}

On the 105-pair split (Tab.~\ref{tab:t2i_adapter}), we use per-pair evaluation records provided by the authors of Hyperion~\cite{hyperion} for four trained adapters and evaluate MegaStyle-FLUX~\cite{megastyle} locally. Our four-step Chiaro ranks first in CSD and SCH (0.4317), ranks second in CLIP-T behind USO, and ties MegaStyle-FLUX at zero under-transfer failures. Across five random seeds, Chiaro achieves $\SCH=0.4278\pm0.0031$ and exceeds the reported SCH of all five adapters on every seed, with $0.00\%$ failures throughout (Supplementary Material, Tab.~XI).

\begin{figure*}[!t]
\centering\includegraphics[width=0.95\textwidth]{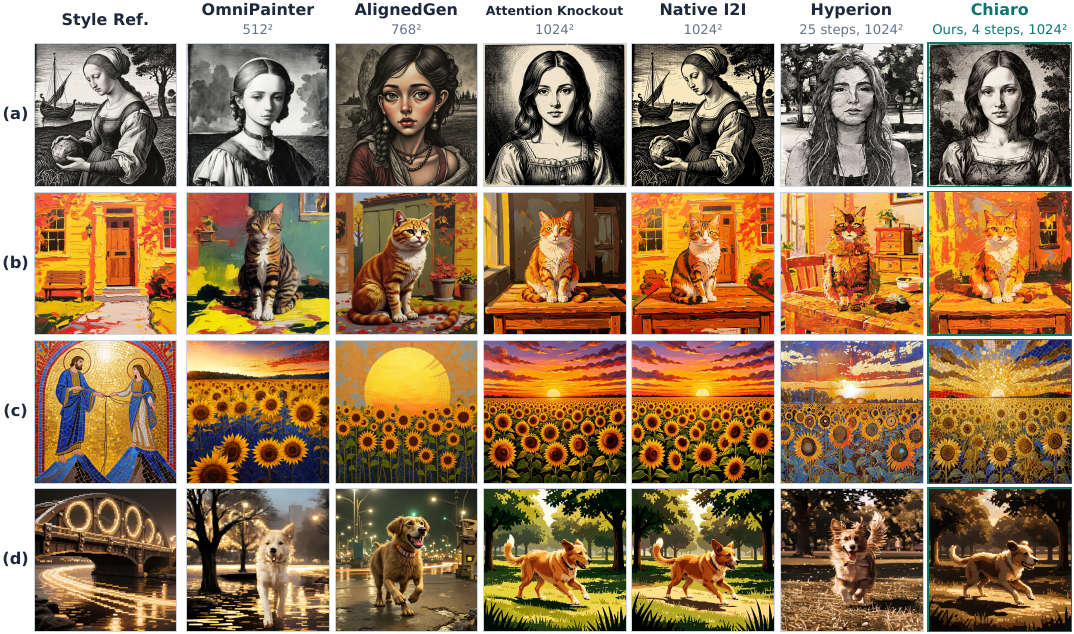}
\caption{Qualitative T2I comparison. The prompts and styles are: (a) ``Portrait of a young woman'' (engraving), (b) ``A cat sitting on a wooden table'' (impasto), (c) ``A ﬁeld of sunﬂowers at sunset'' (mosaic), and (d) ``A dog running in a park'' (pixel art). Additional visual results are available on our 
\href{https://jiagengyun-cs.github.io/chiaro_project/}{project page}.
}
\label{fig:t2i_qual}
\end{figure*}

Fig.~\ref{fig:t2i_qual} illustrates the differences in style fidelity and prompt alignment. Native I2I copies the reference woman and globe in (a) and the doorway in (b). In (c), Attention Knockout renders the sky in smooth bands of color, while Hyperion produces much finer mosaic tiles than those in the reference. Chiaro reproduces the larger gold tiles and their curved arrangement around the sun. In (d), Chiaro better preserves the characteristic stepped edges of pixel art along the dog's silhouette.

\subsection{Image-to-Image Style Transfer}\label{sec:exp_i2i}
\begin{table*}[!t]
\centering
\caption{I2I style transfer comparison (Adp.: trained adapter, Edit: instruction-based editor, TF: training-free). \textbf{Bold} and \underline{underline} mark the best and second-best results.}
\label{tab:i2i}
\footnotesize
\setlength{\tabcolsep}{0pt}
\renewcommand{\arraystretch}{1.05}
\begin{tabular*}{\textwidth}{@{\extracolsep{\fill}}lcrrrrrrrr@{}}
\toprule
Method & Type / Steps & CSD$\uparrow$ & CLIP-I$\uparrow$ & STM$\uparrow$ & LPIPS$\downarrow$ & FID$_{64}$$\downarrow$ & ArtFID$_{64}$$\downarrow$ & SCH$\uparrow$ & Fail\%$\downarrow$ \\
\midrule
IP-Adapter (FLUX)~\cite{ipadapter} & Adp. & 0.1597 & 0.6233 & 0.4650 & \textbf{0.5576} & 17.00 & 28.00 & 0.3154 & 92.50 \\
Qwen-Image-Edit~\cite{qwenimageedit} & Edit & 0.3431 & \underline{0.7084} & 0.4050 & 0.6630 & 7.50 & 14.10 & 0.4930 & 47.50 \\
USO (FLUX)~\cite{uso} & Adp. & 0.5096 & \textbf{0.7658} & 0.2630 & 0.6655 & 8.90 & 16.50 & 0.6247 & \textbf{0.00} \\
CSGO (SDXL)~\cite{csgo} & Adp. & 0.5572 & 0.6886 & 0.3630 & \underline{0.6563} & 15.10 & 26.70 & 0.6194 & 2.50 \\
Hyperion~\cite{hyperion} & TF / 25 & \textbf{0.7120} & 0.6600 & \textbf{0.7160} & 0.6958 & \underline{5.40} & \underline{10.90} & \underline{0.6855} & \textbf{0.00} \\
\textbf{Chiaro (Ours)} & TF / 4 & \underline{0.6983} & 0.6829 & \underline{0.6068} & 0.7543 & \textbf{3.74} & \textbf{8.32} & \textbf{0.6905} & \textbf{0.00} \\
\bottomrule
\end{tabular*}
\end{table*}

Using the same WCT and style schedules as T2I, Chiaro performs inversion-free I2I in four forward passes. On the I2I benchmark (Tab.~\ref{tab:i2i}), following Hyperion's official evaluation protocol~\cite{hyperion}, Chiaro achieves the highest mean SCH (0.6905 vs.\ 0.6855 for Hyperion) and the lowest $\mathrm{FID}_{64}$ and $\mathrm{ArtFID}_{64}$, tying with Hyperion and USO at zero under-transfer failures. Among the baselines, trained adapters and Qwen-Image-Edit either transfer weak brushwork or yield high $\mathrm{ArtFID}_{64}$. Compared with 25-step Hyperion, Chiaro scores lower on CSD and STM and higher on LPIPS, while achieving higher semantic content alignment (CLIP-I) and closer style distribution matching ($\mathrm{FID}_{64}$).

\begin{figure*}[!t]
\centering\includegraphics[width=0.95\textwidth]{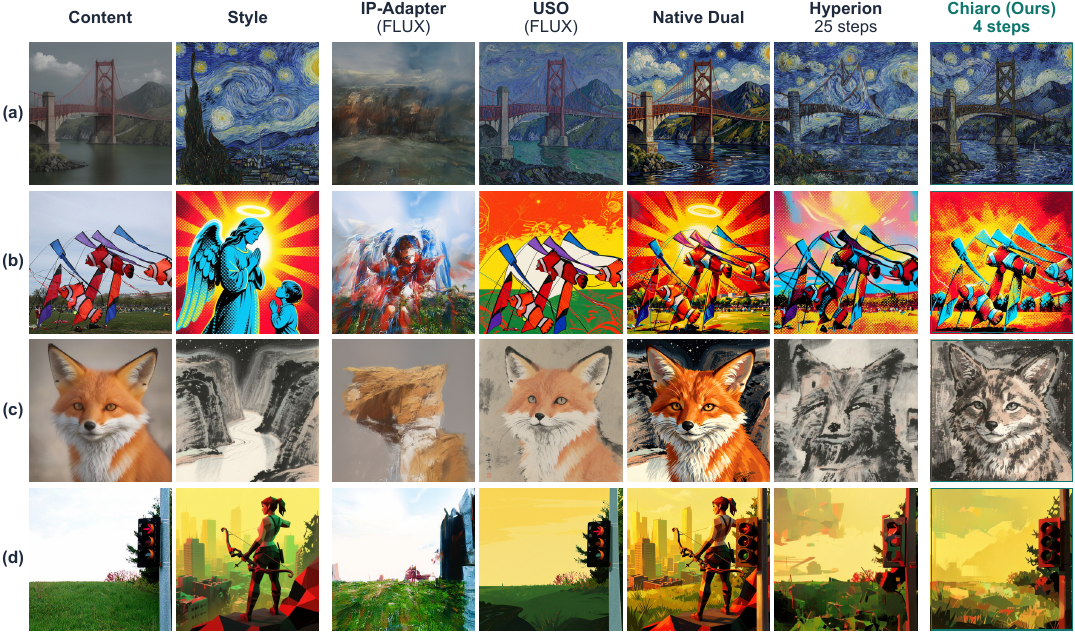}
\caption{Qualitative I2I comparison (Hyperion at $512^2$; Chiaro at $1024^2$). Additional visual results are available on our 
\href{https://jiagengyun-cs.github.io/chiaro_project/}{project page}.
}
\label{fig:i2i_qual}
\end{figure*}

Qualitatively (Fig.~\ref{fig:i2i_qual}), IP-Adapter loses the foreground subjects in (a) and (c), while USO retains the original orange fur of the fox in (c). Native Dual copies reference objects such as the halo in (b) and the archer in (d). Hyperion obscures the diagonal braces of the bridge tower with swirling brushstrokes in (a) and renders the fox's eyes as dark strokes in (c). Chiaro preserves the bridge structure and facial features while transferring the brushwork of the respective references.

\subsection{Comprehensive Ablation Studies}\label{sec:exp_ablation}
\begin{table}[!tb]
\centering
\caption{Component ablation studies. \textbf{Bold} marks the best result in each column.}
\label{tab:ablation}
\scriptsize
\setlength{\tabcolsep}{0pt}
\renewcommand{\arraystretch}{1.08}
\begin{tabular*}{\columnwidth}{@{\extracolsep{\fill}}lrrrrrrr@{}}
\toprule
Configuration & CSD$\uparrow$ & CLIP-T$\uparrow$ & SCH$\uparrow$ & STM$\uparrow$ & Lay.$\downarrow$ & Gram$\downarrow$ & Fail\%$\downarrow$ \\
\midrule
Native I2I & 0.5358 & 0.3051 & 0.4043 & 0.5431 & 0.3852 & 5.3412 & 7.50 \\
KO only & 0.4179 & \textbf{0.3133} & 0.3618 & 0.4795 & 0.3407 & 5.6930 & 15.00 \\
KO + $\hat{x}_0$-WCT & 0.5074 & 0.3098 & 0.3964 & 0.5590 & \textbf{0.3384} & 4.2794 & 2.50 \\
KO + Pre-RoPE & 0.5947 & 0.3011 & 0.4232 & 0.6097 & 0.3522 & 3.7649 & 2.50 \\
w/ Noisy WCT & 0.6327 & 0.2955 & 0.4324 & 0.6844 & 0.3528 & 3.4099 & \textbf{0.00} \\
\cmidrule(lr){1-8}
\textbf{Chiaro (Ours)} & \textbf{0.6593} & 0.2955 & \textbf{0.4413} & \textbf{0.7216} & 0.3521 & \textbf{3.0839} & \textbf{0.00} \\
\bottomrule
\end{tabular*}
\end{table}

\textbf{Component ablation.} Tab.~\ref{tab:ablation} isolates our core components on a 40-pair dense T2I subset (8 dense styles $\times$ 5 prompts, where $u=0$). Starting from Native I2I, attention knockout alone (KO only) reduces layout leakage but weakens brushwork and raises the failure rate to 15.00\%. Adding either clean-latent $\hat{x}_0$-WCT or the deep pre-RoPE branch improves style fidelity and texture alignment, and combining both in Chiaro eliminates under-transfer failures (15.00\% to 0.00\%) with the highest SCH in Tab.~\ref{tab:ablation} while keeping layout leakage close to KO only. For ``w/ Noisy WCT,'' we apply WCT to the noisy latent after the Euler update using the matched effective step size $\alpha_{\mathrm{eff},t}=\alpha_t(1-\sigma_{t+1}/\sigma_t)$, because applying the nominal weight $\alpha_t$ directly severely degrades prompt alignment (Supplementary Material, Tab.~X). Even with matched step sizes, applying WCT to the noisy state trails Chiaro across CSD, STM, Gram distance, and SCH. Additional controls in Supplementary Material, Sec.~S-II, also show that retaining native RoPE in the auxiliary branch substantially increases spatial sensitivity and layout leakage while lowering CLIP-T, despite a slightly higher point estimate in SCH.

\begin{figure*}[!t]
\centering\includegraphics[width=0.90\textwidth]{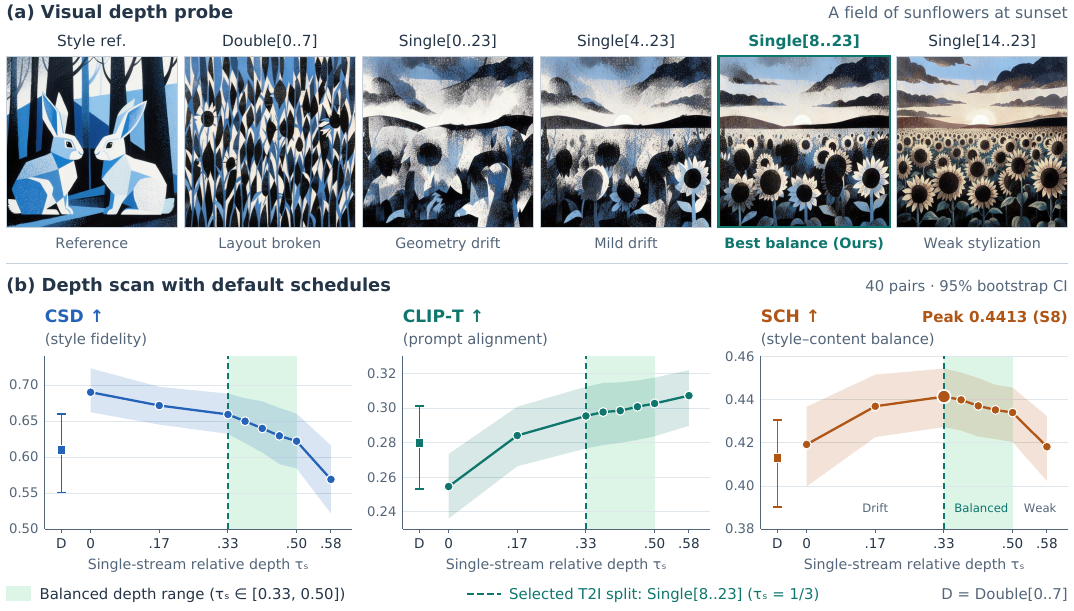}
\caption{Controlled depth probing. (a) Visual progression on ``A field of sunflowers at sunset.'' (b) Comparison of nine injection ranges:
\texttt{Double[0..7]} and \texttt{Single[$k$..23]}
with $k\in\{0,4,8,9,10,11,12,14\}$.
The green band indicates $\tau_s\in[0.33,0.50]$,
and the shaded intervals show 95\% bootstrap CIs.
}
\label{fig:depth_probe}
\end{figure*}

\textbf{Depth scan and window placement.} Probing nine injection ranges shows that injecting style into \texttt{Double[0..7]} disrupts global composition, while starting at \texttt{Single[0]} or \texttt{Single[4]} still deforms object geometry (Fig.~\ref{fig:depth_probe}(a)). Across starting blocks 8--12, delaying injection improves prompt alignment as style fidelity declines (Fig.~\ref{fig:depth_probe}(b)). We select $\ell^*=8$ ($\tau_s=1/3$) for T2I because \texttt{Single[8..23]} achieves the highest mean SCH among the tested starts. When the window length is fixed at 10 blocks, the middle placement \texttt{Single[7..16]} likewise yields higher mean SCH than shallow or deep windows (Supplementary Material, Tab.~X), confirming that block depth continues to govern the style-content trade-off at a fixed window length.

\begin{table}[!tb]
\centering
\caption{Ablation of asymmetric depth routing for I2I style transfer. Results are averaged over four random seeds. \textbf{Bold} marks the best style-content balance (SCH).}
\label{tab:i2i_ablation}
\scriptsize
\setlength{\tabcolsep}{0pt}
\renewcommand{\arraystretch}{1.08}
\begin{tabular*}{\columnwidth}{@{\extracolsep{\fill}}lrrrrrr@{}}
\toprule
& \multicolumn{2}{c}{Style} & \multicolumn{2}{c}{Content} & \multicolumn{2}{c}{Balance} \\
\cmidrule(lr){2-3} \cmidrule(lr){4-5} \cmidrule(lr){6-7}
Routing Variant & CSD$\uparrow$ & STM$\uparrow$ & CLIP-I$\uparrow$ & DINO$\uparrow$ & SCH$\uparrow$ & Fail\%$\downarrow$ \\
\midrule
Native Dual (no routing) & 0.5317 & 0.4449 & 0.7627 & 0.6048 & 0.6364 & 16.25 \\
Double-Only ($c=0$) & 0.7599 & 0.7579 & 0.5769 & 0.0578 & 0.6620 & 0.00 \\
No Content Cutoff ($c=24$) & 0.6769 & 0.6016 & 0.7025 & 0.4905 & 0.6896 & 0.00 \\
Shallow Style (\texttt{S[0..9]}) & 0.7558 & 0.6468 & 0.6012 & 0.1443 & 0.67{}41 & 0.00 \\
No Pre-RoPE Style Branch & 0.5531 & 0.4040 & 0.7332 & 0.5702 & 0.6367 & 4.38 \\
\cmidrule(lr){1-7}
\textbf{Chiaro (Ours, $\ell^*=10$)} & 0.6983 & 0.6068 & 0.6829 & 0.4243 & \textbf{0.6905} & 0.00 \\
\bottomrule
\end{tabular*}
\end{table}

\begin{figure*}[!t]
\centering\includegraphics[width=0.96\textwidth]{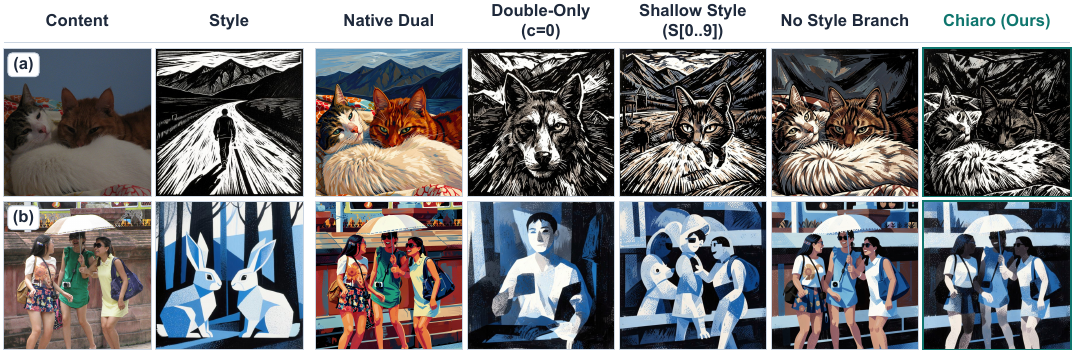}
\caption{Qualitative ablation of I2I asymmetric depth routing (\texttt{No Style Branch} corresponds to removing the pre-RoPE style branch in Tab.~\ref{tab:i2i_ablation}).}\label{fig:i2i_routing}
\end{figure*}

\textbf{Asymmetric depth routing (I2I).} Tab.~\ref{tab:i2i_ablation} and Fig.~\ref{fig:i2i_routing} evaluate each routing design choice. Without routing, Native Dual incurs a 16.25\% failure rate, leaking a mountain backdrop onto the cats in (a) and producing coarse flat color blocks rather than the reference geometric facets in (b). Restricting content attention to double-stream blocks ($c=0$) or injecting style into shallow single-stream blocks (\texttt{S[0..9]}) raises CSD only by collapsing scene structure (DINO drops to 0.0578 for $c=0$ vs.\ 0.4243 for Chiaro): the two cats merge into a single animal in (a), and the three friends collapse into one figure or acquire rabbit motifs from the reference in (b). With the style branch fixed at \texttt{S[10..23]}, keeping content attention open in all single-stream blocks ($c=24$) yields higher DINO but lower CSD than the default split ($c=10$). Removing the pre-RoPE style branch preserves the subject layout but weakens style transfer, leaving muted shading without woodcut lines in (a) or blue and white geometric planes in (b). Combining shallow content retention with deep pre-RoPE style injection at $\ell^*=10$ achieves the highest mean SCH among the variants in Tab.~\ref{tab:i2i_ablation} with zero failures. Sensitivity to nearby cutoffs and fixed 10-block windows is reported in Supplementary Material, Tab.~VII.

\begin{figure}[!tb]
\centering\includegraphics[width=0.96\columnwidth]{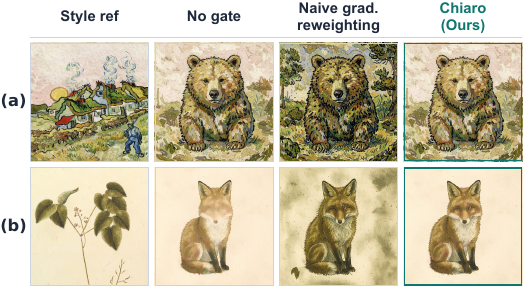}
\caption{Ablation of gated background suppression on (a) a dense oil painting ($u=0$) and (b) a watercolor with a large blank background (The Met 362547, $\rho_{\mathrm{blank}}=0.545$, $u=0.844$).}
\label{fig:ablation}
\end{figure}

\textbf{Gated background suppression.} We evaluate eight artworks with large blank backgrounds (32 pairs) alongside two dense control paintings (8 pairs, $u=0$). On the 32 pairs with blank backgrounds (Supplementary Material, Tab.~VIII), disabling the gate washes out foreground strokes, whereas enabling Eq.~\eqref{eq:blank_gate} in Chiaro raises the mean gradient of the top 30\% of patches from 0.0303 to 0.0416 with only a slight decrease in CSD and SCH, restoring fur detail on the fox in Fig.~\ref{fig:ablation}(b). By contrast, ungated naive gradient reweighting stains blank background regions in (b) and degrades the dense controls, whereas our gated design leaves all dense controls strictly unchanged (an additional dense control is shown in (a)).

\subsection{Inference Efficiency and Memory}\label{sec:complexity}
\begin{table}[!tb]
\centering
\caption{End-to-end T2I runtime and GPU memory cost of training-free methods on an A100-80GB GPU. Grad.: test-time backpropagation (Y/N); \textbf{bold} highlights our method.}
\label{tab:matrix}
\scriptsize\setlength{\tabcolsep}{0pt}\renewcommand{\arraystretch}{1.24}
\begin{tabular*}{\columnwidth}{@{\extracolsep{\fill}}llccrr@{}}
\toprule
Method & Backbone & Grad. & Steps/Res. & A100 (s) & Memory (GB)\\
\midrule
OmniPainter~\cite{omnipainter} & UNet-LCM (0.86B) & N & 6/$512^2$ & 0.48 & 4.38\\
AlignedGen~\cite{alignedgen} & FLUX.1-dev (12B) & N & 30/$768^2$ & 24.38 & 35.75\\
Untwisting RoPE~\cite{untwistingrope} & FLUX.2-klein (9B) & N & 4/$1024^2$ & 9.06 & 37.10\\
Hyperion ($512^2$)~\cite{hyperion} & FLUX.2-klein (9B) & Y & 25/$512^2$ & 14.58 & 49.68\\
Hyperion ($1024^2$)~\cite{hyperion} & FLUX.2-klein (9B) & Y & 25/$1024^2$ & 36.07 & 67.89\\
\textbf{Chiaro (Ours)} & \textbf{FLUX.2-klein (9B)} & \textbf{N} & \textbf{4/$1024^2$} & \textbf{5.49} & \textbf{37.40}\\
\bottomrule
\end{tabular*}
\end{table}

Chiaro requires four forward passes without inversion, backpropagation, or activation caching, reusing encoded reference latents across denoising steps. On an A100-80GB GPU (Tab.~\ref{tab:matrix}), Chiaro completes end-to-end $1024^2$ T2I generation in 5.49\,s with 37.40\,GB peak allocated memory, achieving the lowest latency among the transformer baselines timed in Tab.~\ref{tab:matrix} (including Untwisting RoPE, which executes nine rectified-flow inversion passes before four denoising passes). OmniPainter runs faster at $512^2$ by using a smaller UNet restricted to low-resolution T2I. In a separate profile of five synchronized trials per mode (Supplementary Material, Tab.~IX), end-to-end $1024^2$ I2I takes a median of 9.39\,s (37.72\,GB), and precomputing prompts while offloading the text encoder reduces peak allocated memory to 21.02\,GB for T2I and 21.35\,GB for I2I.

\subsection{User Study}\label{sec:user_study}
\begin{table}[!tb]
\centering
\caption{Percentage of judgments favoring Chiaro over each baseline in stylized T2I generation across ten participants.}
\label{tab:user_study}
\footnotesize
\setlength{\tabcolsep}{0pt}
\renewcommand{\arraystretch}{1.08}
\begin{tabular*}{\columnwidth}{@{\extracolsep{\fill}}lrrr@{}}
\toprule
Baseline & Style (\%) & Prompt (\%) & Overall (\%) \\
\midrule
MegaStyle-FLUX~\cite{megastyle} & 80.5 & 84.3 & 81.9 \\
Hyperion ($1024^2$)~\cite{hyperion} & 96.0 & 94.0 & 96.0 \\
Native I2I~\cite{flux2klein} & 94.0 & 94.0 & 94.0 \\
Attention Knockout~\cite{vlbinding} & 94.0 & 94.0 & 96.0 \\
AlignedGen~\cite{alignedgen} & 100.0 & 100.0 & 100.0 \\
OmniPainter~\cite{omnipainter} & 98.0 & 98.0 & 98.0 \\
\bottomrule
\end{tabular*}
\end{table}

To complement the automatic metrics, we conducted a blind pairwise user study on stylized T2I generation with ten participants. Each participant evaluated 46 image pairs in random order with method names hidden. For each pair, participants selected their preferred image separately for style fidelity, prompt alignment, and overall quality.

As shown in Tab.~\ref{tab:user_study}, participants consistently preferred Chiaro over all six baselines across the three evaluation criteria. Even against MegaStyle-FLUX, the strongest competitor, Chiaro achieved preference rates of 80.5\% for style fidelity, 84.3\% for prompt alignment, and 81.9\% for overall quality. Against each of the other five baselines, Chiaro achieved preference rates ranging from 94.0\% to 100.0\% across all three criteria. These results are consistent with the quantitative trends in Tabs.~\ref{tab:t2i} and~\ref{tab:t2i_adapter}.

\subsection{Applications and Cross-Backbone Generalization}\label{sec:exp_apps}
\begin{figure}[!t]
\centering\includegraphics[width=\columnwidth]{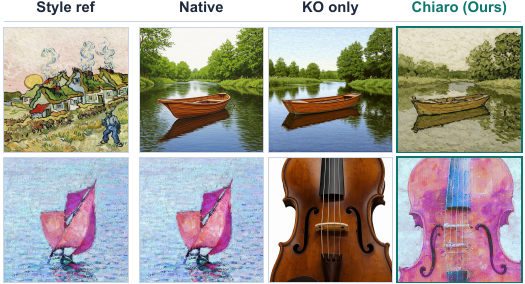}
\caption{Cross-backbone T2I transfer on 50-step FLUX.2-klein-base (top, wooden boat) and 16-step FLUX.3-klein (bottom, violin). All methods share the same prompt and initial noise within each row.
}\label{fig:cross_backbone}
\end{figure}
Without extra training, Chiaro supports continuous strength scaling (Fig.~\ref{fig:teaser}(c)) and dual-reference fusion (Fig.~\ref{fig:teaser}(d)). For both backbones in Fig.~\ref{fig:cross_backbone}, we reuse the normalized I2I depth split $\tau_s\simeq0.42$ ($\ell^*=\round(\tau_s L_s)$) without a new layer search and adapt the schedules to each step count (Supplementary Material, Sec.~S-I). On the 50-step undistilled FLUX.2-klein-base, KO retains the wooden boat but renders the scene with relatively smooth surfaces. Chiaro transfers the olive and ochre palette and pronounced brushstrokes of the reference painting. On the 16-step FLUX.3-klein, Native reproduces the reference sailboat despite the violin prompt. KO recovers the violin but renders it with smooth brown wood against a white background. Chiaro preserves the strings and sound holes while transferring the pink and blue palette and stippled texture of the reference painting.


\section{Conclusion}\label{sec:conclusion}
We addressed fast training-free stylization on frozen step-distilled MMDiTs, diagnosing why attention knockout flattens brushwork, why boosting the indirect prompt path reintroduces reference objects, and how style injection depth affects layout, geometry, and brushwork in four-step denoising. Chiaro combines attention knockout, predicted clean-latent WCT, a deep pre-RoPE style branch, gated background suppression, and asymmetric depth routing to unify four-step T2I generation and inversion-free I2I style transfer. Generating $1024^2$ images in four forward steps without inversion or backpropagation, Chiaro achieves the highest aggregate style-content balance across our T2I and I2I benchmark comparisons. The same framework also supports strength control, dual-reference fusion, and cross-backbone transfer without retraining.
\bibliographystyle{IEEEtran}
\bibliography{bibliography}
\end{document}